\documentclass{article}

\PassOptionsToPackage{numbers, compress}{natbib}
\usepackage[preprint]{custom}

\usepackage[utf8]{inputenc}
\usepackage[T1]{fontenc}
\usepackage{hyperref}
\usepackage{url}
\usepackage{booktabs}
\usepackage{amsfonts}
\usepackage{nicefrac}
\usepackage{microtype}
\usepackage{xcolor}

\usepackage{amsmath}
\usepackage{amssymb}
\usepackage{amsthm}
\usepackage{subcaption}
\usepackage{graphicx}
\usepackage{multirow}
\usepackage{placeins}
\usepackage{wrapfig}
\usepackage{algorithm}
\usepackage{algpseudocode}
\usepackage[most]{tcolorbox}
\usepackage{listings}

\definecolor{paccodekw}{HTML}{0B6E4F}
\definecolor{paccodefn}{HTML}{1D4ED8}
\definecolor{paccodenum}{HTML}{52525B}
\definecolor{diffdelbg}{HTML}{FBEAEA}
\definecolor{diffdelfg}{HTML}{B42318}
\definecolor{diffaddbg}{HTML}{E8F6EE}
\definecolor{diffaddfg}{HTML}{067647}
\newcommand{\paccodeline}[1]{%
  \noindent\strut\hspace{6pt}#1\par
}
\newcommand{\pacdiffdel}[1]{%
  \noindent{\setlength{\fboxsep}{0pt}\colorbox{diffdelbg}{\makebox[\linewidth][l]{\strut\hspace{6pt}\textcolor{diffdelfg}{-}\phantom{ }#1}}}\par
}
\newcommand{\pacdiffadd}[1]{%
  \noindent{\setlength{\fboxsep}{0pt}\colorbox{diffaddbg}{\makebox[\linewidth][l]{\strut\hspace{6pt}\textcolor{diffaddfg}{+}\phantom{ }#1}}}\par
}

\usepackage{enumitem}

\setlist[itemize]{leftmargin=*}
\setlist[enumerate]{leftmargin=*}

\usepackage[left]{lineno}
\makeatletter
\AtBeginDocument{%
  \@ifpackageloaded{amsmath}{%
    \newcommand*\patchAmsMathEnvironmentForLineno[1]{%
      \expandafter\let\csname old#1\expandafter\endcsname\csname #1\endcsname
      \expandafter\let\csname oldend#1\expandafter\endcsname\csname end#1\endcsname
      \renewenvironment{#1}%
                      {\linenomath\csname old#1\endcsname}%
                      {\csname oldend#1\endcsname\endlinenomath}%
    }%
    \newcommand*\patchBothAmsMathEnvironmentsForLineno[1]{%
      \patchAmsMathEnvironmentForLineno{#1}%
      \patchAmsMathEnvironmentForLineno{#1*}%
    }%
    \patchBothAmsMathEnvironmentsForLineno{equation}%
    \patchBothAmsMathEnvironmentsForLineno{align}%
    \patchBothAmsMathEnvironmentsForLineno{flalign}%
    \patchBothAmsMathEnvironmentsForLineno{alignat}%
    \patchBothAmsMathEnvironmentsForLineno{gather}%
    \patchBothAmsMathEnvironmentsForLineno{multline}%
  }{}%
}
\makeatother

\title{
Proximal Actor-Critic
}

\author{%
  \begin{tabular}{@{}c@{\hspace{2.4em}}c@{\hspace{2.4em}}c@{}}
    \textbf{Zikang Shan}$^{1,2}$ & \textbf{Han Zhong}$^{3\,\dagger}$ & \textbf{Xiaoyu Chen}$^{2}$ \\[-1pt]
    {\footnotesize\normalfont\texttt{shanzikang@stu.pku.edu.cn}} & {\footnotesize\normalfont\texttt{han.zhong@sjtu.edu.cn}} & {\footnotesize\normalfont\texttt{xiaoyuchen@microsoft.com}} \\[7pt]
    \textbf{Hangxing Wei}$^{2}$ & \textbf{Li Zhao}$^{2\,\dagger}$ & \textbf{Liwei Wang}$^{1\,\dagger}$ \\[-1pt]
    {\footnotesize\normalfont\texttt{hangxingwei@microsoft.com}} & {\footnotesize\normalfont\texttt{lizo@microsoft.com}} & {\footnotesize\normalfont\texttt{wanglw@cis.pku.edu.cn}}
  \end{tabular}%
}
\affiliations{$^{1}$Peking University \quad $^{2}$Microsoft Research Asia \quad $^{3}$Shanghai Jiao Tong University}
\titlefootnote[\dagger]{Corresponding authors.}

\begin{document}

\maketitle

\begin{abstract}
Credit assignment is a central driver of sample efficiency in reinforcement learning (RL), and becomes increasingly critical as large language model (LLM) RL shifts toward long-horizon, multi-turn tool use.
Although classical actor-critic methods address credit assignment with a learned value model, critics are largely abandoned in LLM RL in favor of value-free methods because they are difficult to train reliably and rarely justify their cost.
We revisit value modeling and identify two root causes of critic failure: a) squared-error regression conflicts with cross-entropy pretraining, failing to leverage pretrained representations, and b) under proximal policy updates, small value drift is buried in large return variance, corrupting the critic online and misguiding actor learning.
To address both issues, we propose Proximal Actor-Critic (PAC), which replaces squared error with a pretraining-aligned binary cross-entropy objective and adds proximal regularization to online critic updates.
This regularization reduces in closed form to value-space smoothing, suppressing return noise and preventing estimation errors from compounding.
By changing only a few lines of code at zero overhead over standard PPO, PAC scales critics reliably from $0.6$B to $32$B, accurately tracks the evolving policy online, and unlocks aggressive bootstrapping.
On multi-turn search, PAC accelerates training over GRPO with up to $3.7\times$ higher sample efficiency and $2.4\times$ end-to-end wall-clock speedup.
Surprisingly, PAC leads to distinct policy behavior, improving converged accuracy by $+3.3$ points in-distribution and $+7.4$ points zero-shot out-of-distribution while generating $3.1\times$ fewer tokens and invoking $26\%$ fewer tool calls.
These gains emerge only when bootstrapping on our pretraining-aligned critic, which introduces a favorable bias that we hypothesize stems from \emph{pretrained prior regularization} against reward misspecification.
Our results challenge the prevailing skepticism toward value models, unlocking fine-grained credit assignment for efficient, effective, and generalizable LLM reinforcement learning.
\end{abstract}

\section{Introduction}
\label{sec:intro}
\begin{figure}[t]
\centering
\begin{minipage}[t]{0.487\linewidth}
\vspace{0pt}
\includegraphics[width=\linewidth]{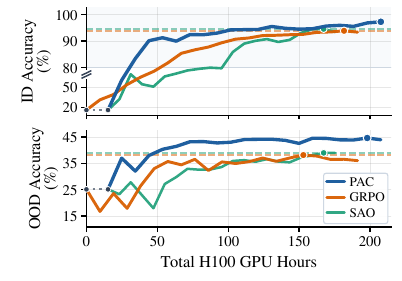}
\end{minipage}\hfill
\begin{minipage}[t]{0.487\linewidth}
\vspace{0pt}
\includegraphics[width=\linewidth]{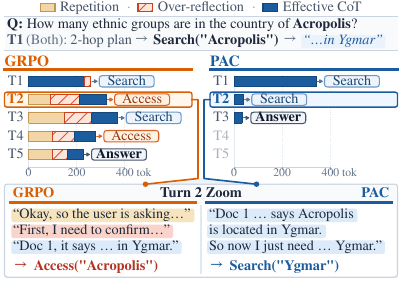}
\end{minipage}
\caption{\textbf{Proximal Actor-Critic (PAC) accelerates multi-turn RL while learning a more generalizable and concise policy.} \emph{Left:} Training Qwen3-$8$B on SearchGym, PAC learns much faster in H100 GPU hours even including offline value pretraining, surpassing both GRPO and SAO in peak in-distribution accuracy and zero-shot out-of-distribution accuracy across five Wikipedia benchmarks. \emph{Right:} On a representative rollout, both policies plan thoroughly on Turn $1$, after which GRPO repeatedly restates context, over-reflects, and opens redundant pages, whereas PAC extracts facts directly from search snippets in far fewer turns and tokens.}
\label{fig:teaser}
\end{figure}

Reinforcement learning (RL) plays a central role in post-training large language models (LLMs) from next-token predictors into competent agents~\citep{jaech2024openai,guo2025deepseek,team2025kimi}.
Beyond alignment~\citep{ouyang2022training,rafailov2023direct} and single-turn reasoning~\citep{jaech2024openai,guo2025deepseek,le2022coderl}, the frontier of LLM RL is shifting toward multi-turn, long-horizon agentic tasks~\citep{team2025kimi,zhang2026searchgym}, where external interaction makes rollouts costly to collect and terminal rewards increasingly delayed.
Achieving sample efficiency in this regime thus relies on fine-grained credit assignment~\citep{sutton1998reinforcement}.
In current practice, however, LLM RL defaults to methods such as GRPO~\citep{shao2024deepseekmath} for their simplicity and low overhead, although they assign uniform advantages trajectory-wide without explicit credit assignment and thus come at the cost of sample efficiency.

Classical RL methods, notably PPO with GAE~\citep{schulman2015high,schulman2017proximal}, address credit assignment by learning a value model to estimate fine-grained advantages from delayed terminal rewards, offering a principled path to sample efficiency.
In LLM post-training, however, value models suffer from training instability~\citep{yuan2025s}, often fail to outperform value-free alternatives, and thus cannot justify their memory and compute overhead.
Existing value-based recipes rely on cautious workarounds, such as restricting bootstrapping~\citep{yuan2025s,yue2025vapo} or even freezing attention layers as in recent frontier models like GLM-5.2~\citep{hou2026sao}, limiting what the value model can contribute.
This motivates us to revisit value modeling in LLM RL and ask: \emph{can value models be trained simply and reliably at scale to realize the benefits of fine-grained credit assignment?}

We answer in the affirmative with \textbf{Proximal Actor-Critic (PAC)}, showing that changing just a few lines of code in standard PPO (Section~\ref{sec:method:algo}) makes LLM value modeling reliable and unlocks substantial gains (Figure~\ref{fig:teaser}).
Our primary contributions are as follows.
\begin{enumerate}
    \item We identify two fundamental issues in standard critic training: mean squared error (MSE) regression conflicts with how LLMs are pretrained, and high return noise overwhelms small value changes across proximal policy updates.
    To address both, we design PAC, which replaces MSE with a pretraining-aligned binary cross-entropy objective and applies proximal regularization to online value updates, reducing in closed form to value-space smoothing at zero overhead (Section~\ref{sec:method}).
    \item We show that our critic designs scale value models reliably across model sizes and track the evolving policy online, unlocking aggressive bootstrapping.
    In multi-turn search, PAC outperforms value-free and value-based baselines in sample efficiency and wall-clock speed, even including offline value pretraining.
    Surprisingly, it also achieves stronger converged performance and zero-shot out-of-distribution generalization, and develops distinct policy behavior that yields much more concise reasoning and tool use (Sections~\ref{sec:exp:scaling}--\ref{sec:exp:rl}).
    \item We investigate what drives PAC's gains, isolating them through controlled ablations to bootstrapping on our pretraining-aligned critic.
    We hypothesize that bootstrapping leverages pretrained priors in the critic to regularize credit assignment against reward misspecification.
    Together, these findings point to a role for value models in LLM RL well beyond sample efficiency (Section~\ref{sec:exp:ood}).
\end{enumerate}

\section{Preliminaries}
\label{sec:prelim}
\noindent\textbf{Language Generation as an MDP.}
We model language generation and multi-turn tool interaction as a token-level Markov Decision Process~\citep{sutton1998reinforcement}.
Starting from a prompt $s_0 = x \sim \mathcal{D}$, each state $s_t$ represents the context token sequence at step $t \in \{0, \dots, T-1\}$, from which a policy $\pi_\theta(a_t \mid s_t)$ samples the next token $a_t \in \mathcal{V}$.
The transition dynamics $p_{\mathrm{env}}(s_{t+1} \mid s_t, a_t)$ append $a_t$ to $s_t$, and if $a_t$ is a turn-boundary token, also append the resulting tool observation to form $s_{t+1}$.
Following standard practice, intermediate rewards $r_t$ are zero and only the terminal state receives a bounded reward $r_{T-1} = R(s_T) \in [0, 1]$.
Under policy $\pi$, the value, action-value, and advantage functions are $V^\pi(s_t) = \mathbb{E}_\pi[R(s_T) \mid s_t]$, $Q^\pi(s_t, a_t) = \mathbb{E}_\pi[R(s_T) \mid s_t, a_t]$, and $A^\pi(s_t, a_t) = Q^\pi(s_t, a_t) - V^\pi(s_t)$.

\vspace{0.2em}
\noindent\textbf{Policy Optimization and Advantage Estimation.}
Proximal Policy Optimization (PPO)~\citep{schulman2017proximal} updates $\pi_\theta$ on trajectories sampled from $\pi_{\theta_{\mathrm{old}}}$ by minimizing the clipped surrogate objective
\begin{equation}
    \label{eq:ppo}
    \mathcal{L}_{\mathrm{PPO}}(\theta) = \mathbb{E}_{\tau \sim \pi_{\theta_{\mathrm{old}}}}\left[-\sum_{t=0}^{T-1} \min\Bigl(\rho_t(\theta)\hat{A}_t,\; \mathrm{clip}\bigl(\rho_t(\theta), 1 - \epsilon, 1 + \epsilon\bigr)\hat{A}_t\Bigr)\right],
\end{equation}
where $\rho_t(\theta) = \pi_\theta(a_t \mid s_t)/\pi_{\theta_{\mathrm{old}}}(a_t \mid s_t)$ and $\epsilon > 0$ is the clipping range.
Variants of PPO differ in how the advantage $\hat{A}_t$ is estimated.
GRPO~\citep{shao2024deepseekmath} estimates advantages without a value model by sampling a group of trajectories per prompt and assigning the group-normalized return to every token of each trajectory.
Standard PPO instead learns a value model $v_\phi(s_t)$ to compute Generalized Advantage Estimation (GAE)~\citep{schulman2015high} with parameter $\lambda \in [0, 1]$:
\begin{equation}
    \label{eq:gae}
    \hat{A}_t^\lambda = \sum_{l=0}^{T-1-t} \lambda^l\bigl(r_{t+l} + v_\phi(s_{t+l+1}) - v_\phi(s_{t+l})\bigr),
\end{equation}
where $v_\phi(s_T) := 0$.
At $\lambda = 1$, $\hat{A}_t^1 = R(s_T) - v_\phi(s_t)$ uses $v_\phi$ purely as a baseline without bootstrapping, leaving terminal return noise undamped across tokens.
Setting $\lambda < 1$ performs temporal-difference bootstrapping by exponentially damping distant return noise as $\lambda^{T-1-t}$ in favor of intermediate predictions $v_\phi(s_{t+l})$, yet inaccurate value models bias these bootstrapped advantages and force practical LLM recipes to keep $\lambda$ at or close to $1$~\citep{yuan2025s,yue2025vapo,hou2026sao}.

\vspace{0.2em}
\noindent\textbf{Standard Value Training in LLM RL.}
A standard value model $v_\phi$ initializes from a pretrained LLM by replacing its language modeling head with a scalar linear head that maps each state $s_t$ to $z_t \in \mathbb{R}$, interpreting it directly as the value prediction $v_\phi(s_t)$.
Instead of bootstrapped value targets, practical LLM recipes~\citep{yuan2025s,hou2026sao} train $v_\phi$ by minimizing the mean squared error $\ell_{\mathrm{MSE}}(v_\phi(s_t), y_t) = \tfrac{1}{2}(v_\phi(s_t) - y_t)^2$ toward the raw return $y_t = R(s_T)$.
Value training proceeds in two stages~\citep{ouyang2022training,yuan2025s}: \emph{offline value pretraining} first fits $v_\phi \approx V^{\pi_0}$ on rollouts from the frozen initial policy $\pi_0$, and \emph{online value adaptation} then continually updates $v_\phi$ on rollouts from the current policy $\pi_k$ to track the evolving value function $V^{\pi_k}$.

\section{Proximal Actor-Critic}
\label{sec:method}
We address the root causes of critic unreliability in LLM RL through two core designs: we introduce a pretraining-aligned objective in Section~\ref{sec:method:param}, develop proximal value adaptation in Section~\ref{sec:method:oa}, and present the complete algorithm in Section~\ref{sec:method:algo}.

\subsection{Pretraining-Aligned Objective}
\label{sec:method:param}

Value-based recipes~\citep{yuan2025s,yue2025vapo,hou2026sao} typically train the value model with MSE regression.
We argue that MSE is misaligned with how the LLM was pretrained.
In next-token prediction, a linear head maps hidden states to unbounded logits under softmax cross-entropy, where higher confidence naturally drives larger output magnitudes with bounded gradients.
MSE instead uses the linear head directly for scalar prediction, forcing its output into a bounded range and penalizing values beyond it.
Since value training uses only a tiny fraction of data relative to pretraining, optimizing a misaligned objective needs to overcome strong pretrained priors, turning pretraining into an obstacle instead of a benefit.
To align value training with pretraining, we cast value estimation as learning a Bernoulli distribution $\mathrm{Ber}(v_\phi(s_t))$ with $v_\phi(s_t) = \sigma(z_t)$ on the linear head output $z_t$ under binary cross-entropy
\begin{equation}
    \label{eq:bce}
    \ell_{\mathrm{BCE}}\bigl(v_\phi(s_t), y_t\bigr) = -y_t \log v_\phi(s_t) - (1 - y_t)\log\bigl(1 - v_\phi(s_t)\bigr)
\end{equation}
for bounded targets $y_t \in [0, 1]$.
This objective forms a minimal two-class counterpart to next-token cross-entropy.
It also echoes categorical value learning in deep RL~\citep{bellemare2017distributional,farebrother2024stop}, while requiring no return discretization or additional hyperparameters.
We hypothesize that aligning the value objective with pretraining leverages LLM representations more effectively than MSE, and show in Section~\ref{sec:exp:scaling} that this simple objective shift yields substantial gains across value metrics and scales reliably from $0.6$B to $32$B while MSE struggles.

\subsection{Proximal Value Adaptation}
\label{sec:method:oa}

During online RL, value adaptation updates $v_\phi$ on rollouts from the current policy $\pi_k$ to track the evolving value function $V^{\pi_k}$, conventionally by fitting $v_\phi(s_t)$ directly to sampled terminal returns $R(s_T)$ at every iteration.
Yet under PPO, the policy update from $\pi_{k-1}$ to $\pi_k$ is constrained to be small, limiting the shift in probability mass over future trajectories.
With bounded returns, this implies in turn that the change from $V^{\pi_{k-1}}$ to $V^{\pi_k}$ should also be small.
Meanwhile, the conditional return variance $\mathrm{Var}_{\pi_k}(R(s_T) \mid s_t)$ is typically substantially larger.
Fitting raw returns directly therefore lets return noise dominate this small value drift, motivating a regularization term on the value model.
Under our Bernoulli formulation in Section~\ref{sec:method:param}, we regularize the online update toward the previous value model $v_{k-1}(s_t)$ approximating $V^{\pi_{k-1}}(s_t)$ by minimizing
\begin{equation*}
    \ell_{\mathrm{BCE}}\bigl(v_\phi(s_t), R(s_T)\bigr) + \beta\,D_{\mathrm{KL}}\bigl(\mathrm{Ber}(v_{k-1}(s_t)) \,\|\, \mathrm{Ber}(v_\phi(s_t))\bigr),
\end{equation*}
where $\beta \ge 0$ is a hyperparameter.
Conveniently, we show in Appendix~\ref{app:proofs} that this objective simplifies in closed form, reducing the update to standard $\ell_{\mathrm{BCE}}(v_\phi(s_t), \tilde{y}_t)$ on the value-space smoothed target
\begin{equation}
    \label{eq:prox_obj}
    \tilde{y}_t = \frac{\beta\,v_{k-1}(s_t) + R(s_T)}{1 + \beta}.
\end{equation}
Fitting $\tilde{y}_t$ enjoys two key properties:
\begin{itemize}
    \item \textbf{Variance suppression.} Multiplying $R(s_T)$ by $1/(1 + \beta)$ in $\tilde{y}_t$ reduces the conditional target variance quadratically by $(1 + \beta)^2$.
    \item \textbf{Error contraction.} Multiplying $v_{k-1}(s_t)$ by $\beta/(1 + \beta) < 1$ in $\tilde{y}_t$ alongside unbiased returns $R(s_T)$ contracts its estimation error at each update, preventing errors from compounding across iterations.
\end{itemize}
Setting $\beta = 0$ recovers unregularized updates on raw returns, increasing $\beta$ suppresses target variance while slowing error contraction, and allowing $\beta \to \infty$ degenerates to a frozen critic that never adapts.
Neither extreme is ideal, making $\beta$ a tunable hyperparameter to balance denoising and adaptation.
In Appendix~\ref{app:proof:smooth}, we show that minimizing the squared error between $\tilde{y}_t$ and $V^{\pi_k}(s_t)$ yields an optimal $\beta$ that can be interpreted as an inverse signal-to-noise ratio. In Section~\ref{sec:exp:analysis}, we show that $\beta$ can be tuned cheaply on logged rollouts and is insensitive across a broad range.

Notably, the above analysis relies on smoothing directly in value space instead of parameter space, where commonly used techniques such as target networks in classical RL~\citep{mnih2015human,lillicrap2015continuous} or momentum in optimizers like Adam serve a similar purpose.
However, we argue that those parameter-space mechanisms act through a nonlinear network, leaving their effect on value predictions difficult to analyze and control while incurring a parameter-scale memory footprint.
Operating directly in value space instead provides exact closed-form control with zero memory overhead, and outperforms parameter-space alternatives in Section~\ref{sec:exp:analysis}.

\subsection{Practical Algorithm}
\label{sec:method:algo}

Our algorithm, Proximal Actor-Critic (PAC), redesigns critic training within the two-stage PPO pipeline of Section~\ref{sec:prelim}~\citep{ouyang2022training,yuan2025s} through two modifications.
First, PAC replaces MSE with the pretraining-aligned binary cross-entropy $\ell_{\mathrm{BCE}}$ in Equation~\eqref{eq:bce} across both offline value pretraining and online adaptation.
Second, at each online iteration $k$, PAC fits the value-space smoothed target $\tilde{y}_t$ in Equation~\eqref{eq:prox_obj} instead of raw returns.
This requires neither a target network nor an extra forward pass, adding zero compute or memory overhead over standard PPO while introducing only a single insensitive hyperparameter $\beta$.

On the actor side, maintaining an accurate, pretraining-aligned critic online unlocks aggressive temporal-difference bootstrapping, reducing the sampling variance of subsequent decisions.
Prior recipes pin $\lambda$ at or near $1$ in GAE~\eqref{eq:gae} to avoid policy collapse due to a suboptimal critic, reducing $v_\phi$ to a control-variate baseline that leaves the expected policy gradient largely unchanged while retaining future noise.
PAC instead lowers $\lambda$ well below $1$ to suppress this noise via bootstrapping.
At our choice of $\lambda = 0.9$, the direct signal from the terminal reward halves roughly every $7$ tokens, so the actor learns almost entirely from critic predictions over trajectories of thousands of tokens (Appendix~\ref{app:decomp}).
Beyond the expected gain in sample efficiency, we find that bootstrapping on our critic also improves converged performance and out-of-distribution generalization while shaping a policy behavior that yields much higher token efficiency, which we discuss in Sections~\ref{sec:exp:rl} and~\ref{sec:exp:ood}.
The code snippet below shows the only modifications from standard PPO.

\begin{nolinenumbers}
\begin{tcolorbox}[
  enhanced,
  boxrule=0.45pt,
  colframe=black!18,
  colback=gray!5,
  arc=2pt,
  left=0pt, right=0pt, top=4.5pt, bottom=4.5pt,
  before skip=6pt, after skip=4pt
]
{\fontsize{8.2pt}{10.4pt}\fontfamily{zi4}\selectfont\color{black!88}%
\setlength{\parskip}{0pt}\setlength{\lineskip}{0pt}%
\newcommand{\kw}[1]{\textcolor{paccodekw}{\textbf{#1}}}%
\newcommand{\fn}[1]{\textcolor{paccodefn}{#1}}%
\newcommand{\nm}[1]{\textcolor{paccodenum}{#1}}%
\newcommand{\g}{\phantom{00}}%
\newcommand{\iI}{\phantom{0000}}%
\newcommand{\iII}{\phantom{00000000}}%
\paccodeline{\g\kw{import} torch}
\paccodeline{\g\kw{from} torch.nn.functional \kw{import} \fn{mse\_loss}, \fn{binary\_cross\_entropy\_with\_logits}}
\paccodeline{\g\kw{from} ppo \kw{import} \fn{compute\_gae}, \fn{ppo\_clipped\_loss}}
\paccodeline{}
\paccodeline{\g\kw{def} \fn{ppo\_step}(actor, critic, batch, beta):}
\paccodeline{\g\iI states, actions, old\_log\_probs, rewards, returns = batch}
\paccodeline{\g\iI\kw{with} torch.\fn{no\_grad}():}
\pacdiffdel{\iII old\_values = critic(states)}
\pacdiffadd{\iII old\_values = torch.\fn{sigmoid}(critic(states))}
\vspace{2.5pt}
\pacdiffdel{\iI advantages = \fn{compute\_gae}(rewards, old\_values, lam=\nm{1.0})}
\pacdiffadd{\iI advantages = \fn{compute\_gae}(rewards, old\_values, lam=\nm{0.9})}
\paccodeline{\g\iI log\_probs = actor.\fn{log\_prob}(states, actions)}
\paccodeline{\g\iI actor\_loss = \fn{ppo\_clipped\_loss}(log\_probs, old\_log\_probs, advantages)}
\vspace{2.5pt}
\pacdiffdel{\iI critic\_loss = \fn{mse\_loss}(critic(states), returns)}
\pacdiffadd{\iI targets = (beta * old\_values + returns) / (\nm{1} + beta)}
\pacdiffadd{\iI critic\_loss = \fn{binary\_cross\_entropy\_with\_logits}(critic(states), targets)}
\paccodeline{\g\iI\kw{return} actor\_loss, critic\_loss}
}
\end{tcolorbox}
\end{nolinenumbers}

\section{Experiments}
\label{sec:exp}
We detail our experimental setup in Section~\ref{sec:exp:setup}, evaluate our BCE objective in Section~\ref{sec:exp:scaling}, proximal online updates in Section~\ref{sec:exp:analysis}, and the complete PAC algorithm in Section~\ref{sec:exp:rl}.
Section~\ref{sec:exp:ood} further discusses how a pretraining-aligned critic shapes policy behavior and generalization, pointing to a role for neural value models beyond sample efficiency.

\subsection{Experimental Setup}
\label{sec:exp:setup}

\noindent\textbf{Tasks and Evaluation.}
We evaluate on multi-turn question answering, where an agent gathers and combines facts across an external knowledge base.
The agent interacts with the knowledge base using \texttt{search} for short snippets of matching pages and \texttt{access} to read a page in full, then submits a final answer and receives a binary exact-match reward.
We adopt SearchGym~\citep{zhang2026searchgym}, which constructs its knowledge base over synthetic fictional entities to rule out shortcuts from memorized world knowledge, allowing us both to measure in-distribution (ID) accuracy on the held-out SearchGymBench validation set and to evaluate zero-shot out-of-distribution (OOD) generalization on real-world Wikipedia retrieval across five QA benchmarks, namely Natural Questions~\citep{kwiatkowski2019natural}, HotpotQA~\citep{yang2018hotpotqa}, 2WikiMultiHopQA~\citep{ho2020constructing}, MuSiQue~\citep{trivedi2022musique}, and Bamboogle~\citep{press2023measuring}.

\vspace{0.2em}
\noindent\textbf{Models and Baselines.}
We initialize all models from the Qwen3 family~\citep{yang2025qwen3}, spanning $0.6$B to $32$B parameters for offline value pretraining and Qwen3-$8$B for online adaptation and RL.
In multi-turn RL, we compare PAC under matched rollout budgets against value-free GRPO~\citep{shao2024deepseekmath}, standard value-based PPO following VC-PPO~\citep{yuan2025s}, and SAO, the industry actor-critic recipe in GLM-5.2~\citep{hou2026sao}, deferring full dataset and hyperparameter details to Appendix~\ref{app:implementation}.

\subsection{Offline Value Pretraining and Scaling}
\label{sec:exp:scaling}

\begin{table}[t]
\centering
\caption{\textbf{Offline value pretraining with MSE and BCE across the Qwen3 series.} Entries report three-seed means at the best learning rate per size and objective against Monte Carlo ground-truth values on held-out trajectories. State EV is evaluated overall and across trajectory stages, while \emph{Turn Credit} measures the correlation of single-turn value deltas.}
\label{tab:vp_multiscale}
\vspace{3pt}
\small
\setlength{\tabcolsep}{7.5pt}
\renewcommand{\arraystretch}{1.08}
\begin{tabular}{@{}ll ccccc c@{}}
\toprule
 & & \multicolumn{5}{c}{State Explained Variance (EV, \%)\,$\uparrow$} & Turn Credit\,$\uparrow$ \\
\cmidrule(lr){3-7} \cmidrule(lr){8-8}
Size & Objective & Overall & Initial & Pre-Tool & Post-Tool & Terminal & $\Delta V$ Corr. \\
\midrule
0.6B & MSE & $42.0$ & $33.0$ & $38.0$ & $45.4$ & $53.9$ & $0.314$ \\
 & BCE & $\mathbf{46.9}$ & $\mathbf{34.1}$ & $\mathbf{41.7}$ & $\mathbf{51.3}$ & $\mathbf{66.3}$ & $\mathbf{0.380}$ \\
\midrule
1.7B & MSE & $45.2$ & $29.6$ & $38.2$ & $50.7$ & $57.4$ & $0.317$ \\
 & BCE & $\mathbf{49.8}$ & $\mathbf{30.3}$ & $\mathbf{44.1}$ & $\mathbf{56.5}$ & $\mathbf{68.0}$ & $\mathbf{0.404}$ \\
\midrule
4B & MSE & $49.4$ & $30.2$ & $39.1$ & $56.3$ & $56.5$ & $0.386$ \\
 & BCE & $\mathbf{57.6}$ & $\mathbf{36.5}$ & $\mathbf{49.8}$ & $\mathbf{64.9}$ & $\mathbf{71.9}$ & $\mathbf{0.446}$ \\
\midrule
8B & MSE & $42.6$ & $29.1$ & $34.7$ & $48.1$ & $44.3$ & $0.321$ \\
 & BCE & $\mathbf{57.0}$ & $\mathbf{36.3}$ & $\mathbf{48.8}$ & $\mathbf{64.2}$ & $\mathbf{72.0}$ & $\mathbf{0.452}$ \\
\midrule
14B & MSE & $50.1$ & $29.6$ & $43.2$ & $57.2$ & $64.8$ & $0.336$ \\
 & BCE & $\mathbf{57.3}$ & $\mathbf{34.1}$ & $\mathbf{48.8}$ & $\mathbf{65.2}$ & $\mathbf{74.0}$ & $\mathbf{0.469}$ \\
\midrule
32B & MSE & $53.7$ & $30.4$ & $45.3$ & $62.0$ & $66.1$ & $0.378$ \\
 & BCE & $\mathbf{59.6}$ & $\mathbf{34.7}$ & $\mathbf{48.8}$ & $\mathbf{68.2}$ & $\mathbf{74.3}$ & $\mathbf{0.473}$ \\
\bottomrule
\end{tabular}%

\end{table}

\noindent\textbf{Setup.}
We compare MSE and BCE value models across Qwen3 sizes from $0.6$B to $32$B, trained on rollouts from the Qwen3-$8$B initial policy $\pi_0$ with raw terminal returns.
For each model size and objective, we sweep a wide range of learning rates under cosine decay across three random seeds and select the best learning rate at the final checkpoint.
We evaluate on held-out $\pi_0$ trajectories with turn-level ground-truth values estimated via Monte Carlo continuation rollouts.
Specifically, we measure state explained variance (EV) both \emph{Overall} and across four trajectory stages, namely \emph{Initial} at the prompt before any tool call, \emph{Pre-Tool} and \emph{Post-Tool} immediately before and after each tool observation, and \emph{Terminal} after the final answer is generated.
Note that \emph{Pre-Tool} and \emph{Post-Tool} share identical ground truth under deterministic tools, yet observing the tool output makes \emph{Post-Tool} easier to predict.
We also measure \emph{Turn Credit} ($\Delta V$ Corr.), the correlation between predicted and ground-truth value deltas across each turn.
We report the results in Table~\ref{tab:vp_multiscale}.

\vspace{0.2em}
\noindent\textbf{BCE Consistently Outperforms MSE.}
BCE cleanly outperforms MSE across all six model sizes and all six evaluation metrics.
A $4$B BCE model surpasses a $32$B MSE model on every metric, and even the smallest $0.6$B BCE model matches $32$B MSE on \emph{Terminal} and \emph{Turn Credit} while exceeding it on \emph{Initial}.
Notably, BCE wins across all five EV slices even though EV directly measures squared error, MSE's own training criterion.
Together with our three-seed learning-rate sweeps, winning across every scale and metric rules out seed noise, suboptimal tuning, or single-metric bias, showing that MSE fails to optimize its own objective effectively on pretrained backbones.

\vspace{0.2em}
\noindent\textbf{BCE Preserves Pretrained Capability.}
Across Table~\ref{tab:vp_multiscale}, MSE and BCE sit relatively close at \emph{Initial}, while BCE opens a wide lead across \emph{Post-Tool}, \emph{Turn Credit}, and most sharply at \emph{Terminal}.
This pattern reflects where pretrained capabilities can act.
At \emph{Initial}, SearchGym's synthetic entities rule out prior world knowledge, leaving little information in the prompt alone to predict eventual success.
As the rollout unfolds, actions and tool outputs enter context, so predicting future return increasingly relies on pretrained reasoning over in-context evidence to assess whether the rollout will succeed, especially at \emph{Terminal} where rollout randomness vanishes.
Excelling precisely on these stages shows that BCE leverages pretrained capabilities that MSE fails to utilize.

\vspace{0.2em}
\noindent\textbf{BCE Scales Reliably Across Model Sizes.}
Scaling from $0.6$B to $32$B translates larger backbones into stronger value models under BCE while yielding erratic gains under MSE.
Once evidence enters context under BCE, \emph{Post-Tool} and \emph{Terminal} climb substantially, and crucially, \emph{Turn Credit} scales monotonically across all six sizes.
Under MSE, state EV dips sharply at $8$B, and even at $32$B \emph{Turn Credit} fails to surpass $4$B.
Consistent with Section~\ref{sec:method:param}, MSE struggles on larger backbones, while aligning with pretraining lets BCE turn model scale into sharper credit assignment.

\subsection{Online Value Adaptation}
\label{sec:exp:analysis}

\noindent\textbf{Setup.}
We evaluate online value adaptation by updating value models over rollouts logged from a GRPO run, isolating critic adaptation from actor updates.
We select the first $300$ steps to span the main phase of policy improvement before it plateaus.
Starting from the pretrained value models in Table~\ref{tab:vp_multiscale}, we sweep learning rates and hyperparameters and evaluate the best configuration at the final step on held-out trajectories with Monte Carlo ground-truth values.

\vspace{0.2em}
\noindent\begin{minipage}{\linewidth}
\begin{wrapfigure}{r}{0.46\textwidth}
\centering
\includegraphics[width=\linewidth]{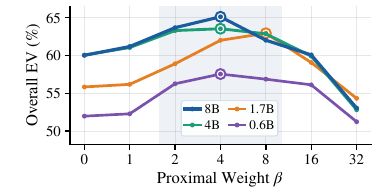}
\captionsetup{width=0.82\linewidth}
\caption{\textbf{Sensitivity to proximal weight $\beta$ across critic scales.} Final Overall EV for $0.6$B to $8$B value models under the online adaptation setup of Table~\ref{tab:oa_main}, taking the best learning rate at each $\beta$. Ringed points mark each scale's peak, and shading highlights $\beta \in [2, 8]$.}
\label{fig:oa_beta}
\end{wrapfigure}
\noindent\textbf{PAC Outperforms Online Baselines.}
In Table~\ref{tab:oa_main}, parameter-space alternatives such as SAO and Target Network fail to improve upon simple Unregularized updates.
By smoothing directly in value space, PAC outperforms all baselines across every metric, achieving substantially higher state EV and \emph{Turn Credit} with near-zero bias.

\vspace{0.2em}
\noindent\textbf{Scale Invariance and Robustness of $\beta$.}
Across critic scales from $0.6$B to $8$B in Figure~\ref{fig:oa_beta}, \emph{Overall} EV consistently peaks within $\beta \in [2, 8]$ and around $\beta = 4$ on three of four sizes, showing that $\beta$ is both insensitive to tuning and largely invariant to critic scale.
This matches the inverse signal-to-noise ratio interpretation in Section~\ref{sec:method:oa}, placing the optimal $\beta$ well above $1$ as return noise dominates value drift.
In practice, offline rollout replay cheaply tunes both $\beta$ and the often undertuned critic learning rate, and scale invariance even allows identifying a working $\beta$ from small critics.
\par
\end{minipage}
\par

\begin{table}[!ht]
\centering
\caption{\textbf{Online value adaptation for tracking an evolving policy.} Starting from the pretrained BCE value model in Table~\ref{tab:vp_multiscale}, each method updates over rollouts logged across $300$ steps of an improving policy to isolate critic adaptation, reporting its best swept configuration at the final step against Monte Carlo ground-truth values. \emph{Bias} denotes the mean prediction offset from ground truth in percentage points.}
\label{tab:oa_main}
\vspace{3pt}
\small
\setlength{\tabcolsep}{4.6pt}
\renewcommand{\arraystretch}{1.08}
\begin{tabular}{@{}l ccccc r c@{}}
\toprule
 & \multicolumn{5}{c}{State Explained Variance (EV, \%)\,$\uparrow$} & & Turn Credit\,$\uparrow$ \\
\cmidrule(lr){2-6} \cmidrule(lr){8-8}
Method & Overall & Initial & Pre-Tool & Post-Tool & Terminal & Bias (pp) & $\Delta V$ Corr. \\
\midrule
Frozen & $9.9$ & $8.4$ & $11.1$ & $11.0$ & $23.7$ & $-54.4$ & $0.017$ \\
SAO~\citep{hou2026sao} & $57.9$ & $34.0$ & $53.9$ & $60.0$ & $70.2$ & $-2.1$ & $0.172$ \\
Target Network & $59.1$ & $36.2$ & $55.4$ & $61.0$ & $73.7$ & $-4.1$ & $0.180$ \\
Unregularized & $60.0$ & $36.5$ & $56.6$ & $62.0$ & $73.6$ & $-1.9$ & $0.189$ \\
PAC & $\mathbf{65.1}$ & $\mathbf{39.8}$ & $\mathbf{63.8}$ & $\mathbf{67.3}$ & $\mathbf{76.6}$ & $\mathbf{-0.2}$ & $\mathbf{0.238}$ \\
\bottomrule
\end{tabular}%

\end{table}
\FloatBarrier
\subsection{End-to-End Multi-Turn Reinforcement Learning}
\label{sec:exp:rl}

\begin{table}[t]
\centering
\caption{\textbf{End-to-end RL performance across in-distribution complexity, OOD generalization, and inference cost.} Each method is evaluated at its best ID checkpoint over $1{,}000$ RL steps. ID accuracy and inference cost are measured on SearchGymBench, and OOD accuracy is evaluated zero-shot across five Wikipedia benchmarks.}
\label{tab:rl_complexity}
\vspace{3pt}
\small
\setlength{\tabcolsep}{4.8pt}
\renewcommand{\arraystretch}{1.08}
\begin{tabular}{@{}l ccccc c rr@{}}
\toprule
 & \multicolumn{5}{c}{ID Accuracy (\%)\,$\uparrow$} & OOD\,$\uparrow$ & \multicolumn{2}{c}{Inference Cost\,$\downarrow$} \\
\cmidrule(lr){2-6} \cmidrule(lr){7-7} \cmidrule(l){8-9}
Method & Overall & $1$--$4$ Hop & $5$--$6$ Hop & Parallel & $7$--$12$ Hop & Acc.\ (\%) & Tokens & Tool Calls \\
\midrule
VC-PPO & $54.5$ & $71.8$ & $20.1$ & $51.1$ & $6.5$ & $16.9$ & $2{,}047$ & $8.8$ \\
SAO & $94.5$ & $99.0$ & $93.4$ & $89.0$ & $78.3$ & $39.0$ & $984$ & $6.1$ \\
GRPO & $93.9$ & $98.9$ & $91.7$ & $87.9$ & $76.6$ & $36.5$ & $2{,}672$ & $7.1$ \\
PAC & $\mathbf{97.2}$ & $\mathbf{99.2}$ & $\mathbf{98.1}$ & $\mathbf{95.1}$ & $\mathbf{86.4}$ & $\mathbf{43.9}$ & $\mathbf{853}$ & $\mathbf{5.3}$ \\
\bottomrule
\end{tabular}%

\end{table}

\noindent\textbf{Setup.}
We train Qwen3-$8$B for $1{,}000$ on-policy RL steps with a single actor update over $128$ rollouts per step, using $16$ prompts with $8$ rollouts each for GRPO and $128$ prompts with $1$ rollout each for value-based methods.
Every $50$ steps, we evaluate ID accuracy on SearchGymBench and zero-shot OOD accuracy across the five Wikipedia benchmarks in Section~\ref{sec:exp:setup}.

\begin{figure}[!htbp]
\centering
\includegraphics[width=\linewidth]{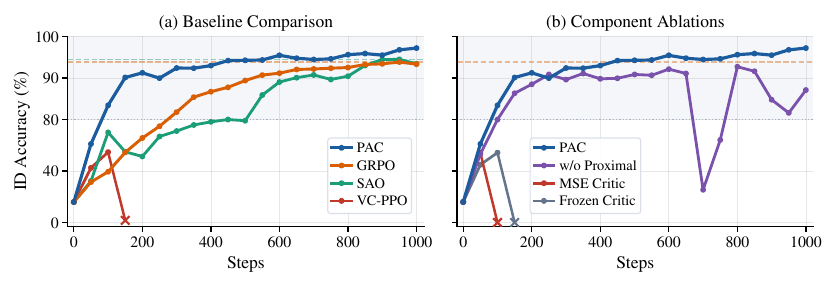}
\caption{\textbf{End-to-end RL training curves against baselines and ablations.} Over $1{,}000$ RL steps, dashed lines mark baseline peaks and $\times$ marks early collapse. (a) PAC against GRPO, SAO, and VC-PPO. (b) Ablations of PAC removing proximal regularization, replacing BCE with MSE, or freezing the critic.}
\label{fig:rl_baselines_ablations}
\end{figure}

\vspace{0.2em}
\noindent\textbf{PAC Learns More Accurate, Generalizable, and Concise Policies.}
PAC outperforms both value-based and value-free baselines across ID accuracy, zero-shot OOD generalization, and token efficiency.
Prior value-based recipes offer little benefit over value-free GRPO: VC-PPO collapses early, while SAO matches GRPO at convergence yet learns more slowly and remains well below PAC (Figure~\ref{fig:rl_baselines_ablations}).
Against GRPO, PAC reaches a higher ID accuracy of $97.2\%$ versus $93.9\%$ (Figure~\ref{fig:teaser}), where only the easiest $1$--$4$ hop queries saturate for both methods while PAC leads across all harder splits by up to $+9.8$ points on $7$--$12$ hop problems (Table~\ref{tab:rl_complexity}).
PAC also improves zero-shot OOD accuracy by $+7.4$ points over GRPO.
Beyond higher accuracy, PAC solves tasks with $3.1\times$ fewer generated tokens and $26\%$ fewer tool calls, indicating distinct policy behavior that we examine below.

\begin{table}[t]
\centering
\caption{\textbf{Sample efficiency, wall-clock speedup, and OOD generalization across ID accuracy thresholds.} Each row evaluates the first checkpoint reaching the target ID accuracy, where $93.9\%$ and $97.2\%$ correspond to the peak ID accuracies of GRPO and PAC, respectively. PAC wall-clock time includes offline value pretraining.}
\label{tab:rl_milestones}
\vspace{3pt}
\small
\setlength{\tabcolsep}{6.8pt}
\renewcommand{\arraystretch}{1.08}
\begin{tabular}{@{}l r rr r rr r rr@{}}
\toprule
 & \multicolumn{3}{c}{Online Rollouts (k)\,$\downarrow$} & \multicolumn{3}{c}{H100 GPU Hours (h)\,$\downarrow$} & \multicolumn{3}{c}{OOD Acc.\ (\%)\,$\uparrow$} \\
\cmidrule(lr){2-4} \cmidrule(lr){5-7} \cmidrule(lr){8-10}
ID Acc. & GRPO & \multicolumn{2}{c}{PAC} & GRPO & \multicolumn{2}{c}{PAC} & GRPO & \multicolumn{2}{c}{PAC} \\
\midrule
$\ge 85.0\%$ & $44.8$ & $\mathbf{19.2}$ & $2.3\times$ & $67.0$ & $\mathbf{44.1}$ & $1.5\times$ & $34.4$ & $\mathbf{38.0}$ & $+3.6$ \\
$\ge 90.0\%$ & $70.4$ & $\mathbf{19.2}$ & $3.7\times$ & $105.2$ & $\mathbf{44.1}$ & $2.4\times$ & $34.9$ & $\mathbf{38.0}$ & $+3.1$ \\
$\ge 93.9\%$ & $121.6$ & $\mathbf{57.6}$ & $2.1\times$ & $181.7$ & $\mathbf{101.9}$ & $1.8\times$ & $36.5$ & $\mathbf{43.0}$ & $+6.5$ \\
$\ge 95.0\%$ & -- & $\mathbf{76.8}$ & -- & -- & $\mathbf{130.7}$ & -- & -- & $\mathbf{44.2}$ & -- \\
$\ge 97.2\%$ & -- & $\mathbf{128.0}$ & -- & -- & $\mathbf{207.7}$ & -- & -- & $\mathbf{43.9}$ & -- \\
\bottomrule
\end{tabular}%

\end{table}

\vspace{0.2em}
\noindent\textbf{PAC Achieves High Sample Efficiency and Wall-Clock Speedup.}
PAC achieves the above gains with substantially fewer rollouts and less total compute than value-free GRPO, despite maintaining a value model (Figure~\ref{fig:teaser} and Table~\ref{tab:rl_milestones}).
Even with offline value pretraining included, PAC requires $2.1\times$ to $3.7\times$ fewer rollouts and $1.5\times$ to $2.4\times$ fewer H100 GPU hours across all accuracy thresholds GRPO reaches, matching GRPO's converged accuracy with $2.1\times$ fewer rollouts and a $1.8\times$ wall-clock speedup.

\vspace{0.2em}
\noindent\textbf{PAC Develops Distinct Policy Behavior.}
Both GRPO and PAC plan thoroughly on the first turn, averaging $324.3$ and $349.7$ tokens, yet diverge sharply afterward (Figure~\ref{fig:teaser}).
On subsequent turns, GRPO consistently restates earlier steps and over-reflects, keeping each turn at $343.9$ tokens, while PAC focuses on each new observation and uses only $97.2$ tokens.
Moreover, GRPO routinely calls \texttt{access} after \texttt{search} to open full pages, while PAC extracts facts directly from \texttt{search} snippets when available, driving its $26\%$ reduction in tool calls.
Although SAO also generates fewer tokens overall, it cuts first-turn planning to $176.0$ tokens while retaining GRPO's repetitive mid-turn reasoning at $139.2$ tokens per turn and unnecessary \texttt{access} calls.
We revisit what drives these behaviors in Section~\ref{sec:exp:ood}.

\vspace{0.2em}
\noindent\textbf{Both PAC Critic Designs Are Necessary.}
Beyond standalone critic evaluation in Sections~\ref{sec:exp:scaling} and~\ref{sec:exp:analysis}, we further ablate both critic designs in end-to-end RL (Figure~\ref{fig:rl_baselines_ablations}).
Removing our BCE objective in favor of MSE causes early policy collapse, while removing proximal regularization suffers severe instability.
Realizing PAC's gains in RL therefore requires both our pretraining-aligned objective and proximal online adaptation.

\subsection{Credit Assignment Beyond Sample Efficiency}
\label{sec:exp:ood}

\begin{table}[t]
\centering
\caption{\textbf{Isolating bootstrapping and critic scale at matched in-distribution accuracy.} All runs train a Qwen3-$8$B actor, using an $8$B critic for PAC by default and a $4$B critic in the final row. Each row evaluates a checkpoint near GRPO's $93.9\%$ peak ID accuracy, except $\lambda = 1.00$ which plateaus lower and is evaluated at $91.2\%$.}
\label{tab:rl_lambda}
\vspace{3pt}
\small
\setlength{\tabcolsep}{6.4pt}
\renewcommand{\arraystretch}{1.08}
\begin{tabular}{@{}l c rrr c@{}}
\toprule
Method & ID Acc.\ (\%)\,$\uparrow$ & Rollouts (k)\,$\downarrow$ & Tokens\,$\downarrow$ & Tool Calls\,$\downarrow$ & OOD Acc.\ (\%)\,$\uparrow$ \\
\midrule
GRPO & $93.9$ & $121.6$ & $2{,}672$ & $7.1$ & $36.5$ \\
PAC, $\lambda = 1.00$ & $91.2$ & $89.6$ & $2{,}909$ & $7.1$ & $36.0$ \\
\midrule
PAC, $\lambda = 0.95$ & $94.1$ & $64.0$ & $1{,}336$ & $6.4$ & $40.1$ \\
PAC, $\lambda = 0.90$ & $94.2$ & $\mathbf{57.6}$ & $1{,}074$ & $5.6$ & $\mathbf{43.0}$ \\
\midrule
PAC, $\lambda = 0.90$ ($4$B critic) & $93.5$ & $108.8$ & $\mathbf{1{,}005}$ & $\mathbf{5.0}$ & $37.8$ \\
\bottomrule
\end{tabular}%

\end{table}

In Section~\ref{sec:exp:rl}, PAC achieves higher sample efficiency, stronger converged policy performance, better zero-shot OOD generalization, and sharper policy behavior.
We isolate these gains, which hold even at matched ID accuracy, to bootstrapping on our pretraining-aligned critic (Table~\ref{tab:rl_lambda}).
Neither PAC without bootstrapping nor bootstrapping a suboptimal critic reproduces them.
Unlike a pure baseline that leaves the expected policy gradient unchanged, bootstrapping biases the RL objective as a learned critic $v_\phi$ is not the exact value function $V^\pi$ (Appendix~\ref{app:decomp}).
In our setup, this bias turns out to be favorable, for reasons we now explain.

We hypothesize that $V^\pi$ inherits the misspecification of the reward function, while our critic $v_\phi$, regularized by pretrained priors, provides more generalizable credit assignment.
As reward functions typically underspecify desired behavior, even $V^\pi$ cannot distinguish generalizable patterns from unintended ones when they have limited impact on obtaining reward, resulting in undesirable behaviors such as GRPO's redundant reasoning in Section~\ref{sec:exp:rl}.
A neural value model that fits $V^\pi$, if regularized by pretrained priors, may more easily capture generalizable patterns supported by its pretrained representations while underfitting such unintended details of $V^\pi$, an effect we term \emph{pretrained prior regularization}.
Indeed, in Table~\ref{tab:rl_lambda}, a $4$B critic still unlocks clear though smaller gains than the $8$B critic, consistent with pretrained knowledge scaling with model size.

Value models in LLM RL are conventionally viewed primarily through the lens of sample efficiency, yet fine-grained credit assignment shapes not only how fast a policy learns, but what policy it learns.
With reliable value training, credit assignment offers a general lever to mitigate reward misspecification and potential reward hacking, improve behavioral and token efficiency, and strengthen generalization.

\section{Related Works}
\label{sec:related}
\noindent\textbf{Value-Based Algorithms.}
Classical actor-critic methods rely on a learned value model for step-level credit assignment, yet training LLM critics on long horizons has proved difficult~\citep{ouyang2022training,wei2026critic}.
VC-PPO~\citep{yuan2025s} makes an initial attempt to stabilize scalar critics by pretraining the value model offline and decoupling GAE so the critic fits Monte Carlo return targets.
Even the recent frontier model GLM-5.2~\citep{hou2026sao} largely retains this setup and resorts to freezing all critic self-attention layers to prevent divergence, illustrating how industry practice contains critic instability through engineering workarounds instead of diagnosing its root causes.
Other works sidestep standard scalar critic training via generative reasoning, regularized or prompt-level representations, and privileged reference conditioning~\citep{zhu2025vrpo,shan2026genac,choi2026poise,zhang2026v_0,venkatraman2026lecritique}, or adjust how the actor consumes imperfect value estimates~\citep{yue2025vapo,fan2025truncated,gong2026segmental,li2026turnppo,liu2025asymmetric} while leaving critic optimization unchanged.
Closer to our objective, recent works~\citep{zhou2026start,zhou2026disppo} adopt distributional and multi-bin classification losses from deep RL~\citep{bellemare2017distributional,farebrother2024stop} on empirical grounds, overlooking how alignment with cross-entropy pretraining governs critic scaling on pretrained LLMs.
Specifically, HL-Gauss PPO~\citep{zhou2026start} introduces a multi-bin Gaussian target with extra bin-count and smoothing-width hyperparameters, and conflates offline value pretraining with online adaptation, leaving online return noise unaddressed.
Staying within the mainstream scalar architecture, PAC resolves both pretraining misalignment and online return noise through parameter-free Bernoulli cross-entropy and closed-form value-space smoothing, unlocking reliable bootstrapping at zero overhead.

\vspace{0.2em}
\noindent\textbf{Value-Free Algorithms.}
To avoid critic instability and memory overhead, most LLM RL pipelines adopt value-free policy gradients such as GRPO~\citep{shao2024deepseekmath}, RLOO~\citep{ahmadian2024back}, and FlashREINFORCE~\citep{hu2026flashreinforce}, alongside related variants~\citep{li2024remax,hu2025reinforce,yu2025dapo,chen2025loop,wang2025ragen}, which broadcast trajectory-level returns uniformly across tokens without explicit credit assignment.
Recent critic-free methods seek finer credit via continuation rollouts and tree search~\citep{kazemnejad2025vineppo,guo2025segment,hou2025treerl,dong2025arpo} at substantial online generation cost, state-collision grouping~\citep{feng2025group,cheng2026graphgpo} restricted to recurring states, or indirect token-level proxies based on entropy, gradient norms, and log-ratios~\citep{wang2025beyond,tan2025gtpo,li2026optimal,li2026oar,kang2026vimpo}.
In contrast, PAC amortizes step-level credit assignment across arbitrary states from single rollouts through a reliable learned critic.

\vspace{0.2em}
\noindent\textbf{Fine-Grained Reward Signals.}
Another line of work addresses sparse outcomes by introducing dense intermediate rewards, either through explicit process reward models and step-level bonuses~\citep{lightman2023let,wang2024math,luo2024improve,qu2025optimizing,ai2026shape} or through implicit rewards derived from outcome-labeled data~\citep{zhong2025dpo,zhong2025brite,yuan2025free,cui2025process}.
Such reward shaping is orthogonal to value modeling, yet modifying the RL objective with a typically static external scorer shifts the optimal solution and invites reward hacking during training.
Value models instead preserve the true task objective and track expected terminal return $V^{\pi_k}(s_t)$ online under the current policy, assigning fine-grained credit without fabricating intermediate rewards.

\section{Conclusion and Limitations}
\label{sec:conclusion}
In this work, we revisit value modeling in LLM RL with Proximal Actor-Critic (PAC), combining a pretraining-aligned binary cross-entropy objective with proximal online regularization.
PAC makes critic scaling and online adaptation reliable, accelerating multi-turn RL while improving converged performance, policy behavior, and out-of-distribution generalization.
Our RL evaluation currently focuses on multi-turn search at the $8$B scale, and the pretrained prior regularization hypothesis in Section~\ref{sec:exp:ood} rests on indirect ablations.
Looking ahead, we believe PAC provides a solid foundation to unlock the broader potential of value models for fine-grained credit assignment in LLM RL.

\bibliographystyle{unsrt}

\newpage
\appendix

\section{Implementation Details}
\label{app:implementation}
\noindent\textbf{Environment, Rollout Protocol, and Evaluation.}
We conduct experiments on SearchGym~\citep{zhang2026searchgym} over a synthetic encyclopedia of $2{,}966$ fictional entity pages.
At each turn, the agent issues at most $1$ tool call, either \texttt{search}, which queries the index and returns the top $5$ matching page titles, URLs, and short abstracts, or \texttt{access}, which opens a given page URL to return its full entry, with each tool observation capped at $1{,}536$ tokens.
Each trajectory allows up to $16$ assistant turns, up to $2{,}048$ prompt tokens, and up to $2{,}048$ generated tokens per turn within a $16{,}384$-token total generation budget, terminating with a binary exact-match reward $R(s_T) \in \{0, 1\}$.
All generation samples with $\text{top-}p = 1.0$ and no top-$k$ truncation, using temperature $1.0$ during RL training and offline rollout collection and temperature $0.6$ during evaluation.
For RL training, we use $25{,}600$ queries filtered to require at least two reasoning hops.
In-distribution validation on SearchGymBench evaluates $642$ held-out queries with $4$ sampled rollouts per query at temperature $0.6$.
Zero-shot out-of-distribution evaluation replaces the synthetic index with a Wikipedia-2018 corpus under the same tool protocol and evaluates at temperature $0.6$ across five benchmarks: $512$ randomly subsampled queries with $1$ rollout each on Natural Questions~\citep{kwiatkowski2019natural}, HotpotQA~\citep{yang2018hotpotqa}, 2WikiMultiHopQA~\citep{ho2020constructing}, and MuSiQue~\citep{trivedi2022musique}, and all $125$ queries with $4$ rollouts each on Bamboogle~\citep{press2023measuring}, reporting unweighted macro-averaged exact match.

\vspace{0.2em}
\noindent\textbf{Offline Value Pretraining.}
Offline value pretraining in Section~\ref{sec:exp:scaling} uses a disjoint split of $4{,}096$ multi-hop queries, sampling $8$ rollouts per query from the initial Qwen3-$8$B policy $\pi_0$ at temperature $1.0$ for $32{,}768$ trajectories in total.
To evaluate Table~\ref{tab:vp_multiscale}, we sample $512$ held-out $\pi_0$ trajectories and estimate ground-truth values using $16$ independent Monte Carlo continuation rollouts branched from the initial prompt and from each post-tool state immediately after appending the tool observation, while using the realized trajectory return at the terminal state.

\vspace{0.2em}
\noindent\textbf{Online Value Adaptation.}
Online value adaptation in Section~\ref{sec:exp:analysis} updates pretrained value models over the logged stream of $128$ rollouts per step from the first $300$ steps of GRPO.
At step $300$, we evaluate each value model on $512$ held-out trajectories sampled from the step-$300$ policy, again branching $16$ Monte Carlo continuation rollouts from the initial prompt and each post-tool state, and measure \emph{Bias} as the mean signed difference between predicted and ground-truth values in percentage points.

\vspace{0.2em}
\noindent\textbf{End-to-End Multi-Turn Reinforcement Learning.}
All end-to-end RL experiments in Section~\ref{sec:exp:rl} initialize the policy from Qwen3-$8$B~\citep{yang2025qwen3} with thinking mode enabled.
We train for $1{,}000$ on-policy steps on $8 \times \text{H100}$ GPUs and evaluate checkpoints every $50$ steps, using this $50$-step schedule both to select each method's best ID checkpoint in Table~\ref{tab:rl_complexity} and to identify the first checkpoint reaching each accuracy threshold in Table~\ref{tab:rl_milestones}.
At each step, we collect $128$ on-policy rollouts at temperature $1.0$, grouped as $16$ prompts with $8$ rollouts each for GRPO and $128$ prompts with $1$ rollout each for value-based methods, and perform $1$ policy update over the full batch of $128$ rollouts using AdamW with constant learning rate $10^{-6}$, asymmetric PPO clipping~\citep{yu2025dapo} in $[0.80, 1.28]$, and neither a KL penalty nor an entropy bonus.
Value-based methods initialize from offline-pretrained Qwen3-$8$B value models, accounting for $15.2$ H100 GPU hours of offline rollout collection and pretraining in wall-clock comparisons, and update the value model for $2$ epochs per step at batch size $128$ following SAO~\citep{hou2026sao}.
PAC trains the full value model under $\ell_{\mathrm{BCE}}$ with proximal weight $\beta = 3$ and GAE $\lambda = 0.90$, while VC-PPO~\citep{yuan2025s} and SAO use MSE with $\beta = 0$ and $\lambda = 0.95$, with self-attention layers frozen in SAO.

\FloatBarrier
\section{Additional Results}
\label{app:ablations}
\subsection{Learning-Rate Sensitivity in Offline Value Pretraining}
\label{app:lr_basin}

\begin{figure}[!htbp]
\centering
\includegraphics[width=\linewidth]{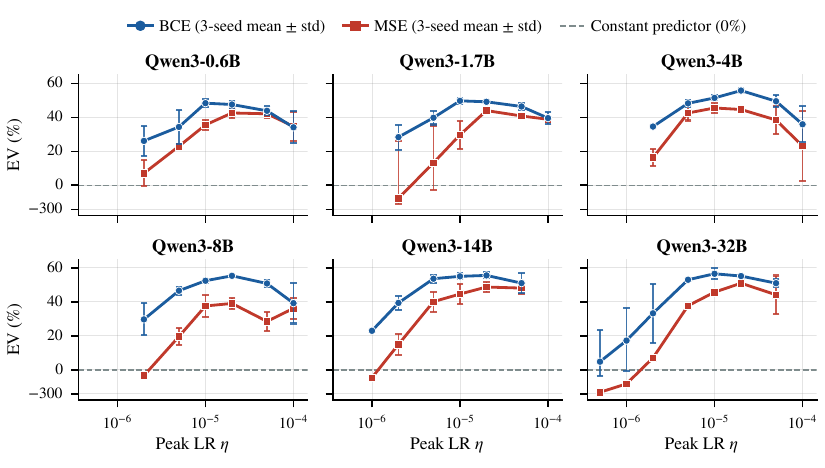}
\caption{\textbf{Offline value pretraining learning-rate basins across the Qwen3 series.} Each point reports the three-seed mean and standard deviation of EV at the final checkpoint under cosine decay. Every entry in Table~\ref{tab:vp_multiscale} lies at a closed interior maximum.}
\label{fig:app_vp_basin}
\end{figure}

Figure~\ref{fig:app_vp_basin} reports the three-seed learning-rate sweeps across all six Qwen3 model sizes from Section~\ref{sec:exp:scaling}.
Every entry in Table~\ref{tab:vp_multiscale} lies at a closed interior maximum, confirming that both objectives are evaluated within well-tuned regimes.
Across scale, BCE maintains a wide, flat positive-EV basin with small cross-seed variance, while MSE's usable window narrows progressively on larger backbones and collapses below zero EV outside a tight range.

\subsection{Response-Length and Turn-Structure Dynamics}
\label{app:behavior_dynamics}

\begin{figure}[!htbp]
\centering
\includegraphics[width=\linewidth]{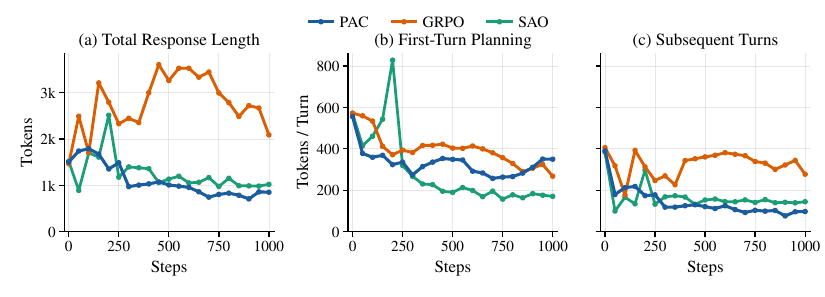}
\caption{\textbf{Evolution of response length and turn structure across $1{,}000$ RL steps on SearchGymBench.} (a) Mean total generated tokens per trajectory. (b) Mean generated tokens on the first assistant turn. (c) Mean generated tokens per intermediate assistant turn.}
\label{fig:app_rl_behavior}
\end{figure}

Figure~\ref{fig:app_rl_behavior} shows how the endpoint turn structures analyzed in Section~\ref{sec:exp:rl} emerge across training on SearchGymBench.
After an initial expansion across all methods as policies acquire multi-turn search, GRPO undergoes sustained length inflation, keeping subsequent turns just as verbose as its initial planning turn throughout training.
SAO instead exhibits a sharp early length burst coinciding with its accuracy dip in Figure~\ref{fig:rl_baselines_ablations}a, and then over-corrects by shrinking first-turn planning and subsequent turns indiscriminately.
PAC avoids both failure modes, maintaining a stable first-turn planning budget throughout training while progressively compressing subsequent turns as policy accuracy climbs.

\subsection{Per-Benchmark Out-of-Distribution Generalization}
\label{app:ood_breakdown}

Table~\ref{tab:ood_main} breaks down the aggregate OOD scores from Sections~\ref{sec:exp:rl} and~\ref{sec:exp:ood} across all five Wikipedia question-answering benchmarks.
Both at matched in-distribution accuracy and at each method's best checkpoint, PAC's generalization advantage holds uniformly across every dataset, with the most pronounced gains on compositional multi-hop retrieval benchmarks such as 2WikiMultiHopQA and HotpotQA.
Among the baselines, VC-PPO degrades uniformly below the initial policy following its early collapse, while SAO improves modestly across four benchmarks yet loses ground on Bamboogle.

\begin{table}[!htbp]
\centering
\caption{\textbf{Per-benchmark zero-shot OOD accuracy comparing PAC against baselines.} \emph{Top:} Checkpoints near GRPO's $93.9\%$ peak ID accuracy. \emph{Bottom:} Best ID checkpoint of each method, with Base denoting the initial Qwen3-$8$B policy at step $0$.}
\label{tab:ood_main}
\vspace{3pt}
\small
\setlength{\tabcolsep}{5.2pt}
\renewcommand{\arraystretch}{1.08}
\begin{tabular}{@{}l c c cccccc@{}}
\toprule
 & & ID\,$\uparrow$ & \multicolumn{6}{c}{OOD Accuracy (\%)\,$\uparrow$} \\
\cmidrule(lr){4-9}
Method & Step & Acc.\ (\%) & NQ & HotpotQA & 2WikiMH & MuSiQue & Bamboogle & Avg \\
\midrule
\multicolumn{9}{@{}l}{\emph{Matched ID Accuracy}} \\
GRPO & $950$ & $93.9$ & $37.7$ & $40.0$ & $35.2$ & $20.3$ & $49.4$ & $36.5$ \\
PAC & $450$ & $94.2$ & $\mathbf{42.6}$ & $\mathbf{47.1}$ & $\mathbf{54.5}$ & $\mathbf{21.1}$ & $\mathbf{49.8}$ & $\mathbf{43.0}$ \\
\midrule
\multicolumn{9}{@{}l}{\emph{Best ID Checkpoint}} \\
Base & $0$ & $15.9$ & $31.4$ & $26.6$ & $21.1$ & $9.6$ & $36.8$ & $25.1$ \\
VC-PPO & $100$ & $54.5$ & $21.3$ & $20.1$ & $19.3$ & $5.3$ & $18.4$ & $16.9$ \\
SAO & $950$ & $94.5$ & $39.8$ & $44.5$ & $43.6$ & $21.7$ & $45.2$ & $39.0$ \\
GRPO & $950$ & $93.9$ & $37.7$ & $40.0$ & $35.2$ & $20.3$ & $49.4$ & $36.5$ \\
PAC & $1000$ & $\mathbf{97.2}$ & $\mathbf{40.8}$ & $\mathbf{48.6}$ & $\mathbf{52.9}$ & $\mathbf{25.4}$ & $\mathbf{52.0}$ & $\mathbf{43.9}$ \\
\bottomrule
\end{tabular}%

\end{table}

\FloatBarrier
\section{Derivations}
\label{app:proofs}

\subsection{Upper Bound on Proximal Value Drift}
\label{app:proof:drift}

In Section~\ref{sec:method:oa}, we motivate proximal regularization from the observation that a small policy update from $\pi_{k-1}$ to $\pi_k$ under bounded returns $R(s_T) \in [0, 1]$ induces only a small value drift $V^{\pi_k}(s_t) - V^{\pi_{k-1}}(s_t)$.
Here we derive an explicit upper bound relating $\bigl(V^{\pi_k}(s_t) - V^{\pi_{k-1}}(s_t)\bigr)^2$ to the step-level KL divergence between $\pi_k$ and $\pi_{k-1}$.

Let $\tau_{\ge t} = (a_t, s_{t+1}, \dots, a_{T-1}, s_T)$ denote the trajectory suffix from state $s_t$, whose distribution under policy $\pi$ is
\begin{equation}
    \mathbb{P}_\pi(\tau_{\ge t} \mid s_t) = \prod_{u=t}^{T-1} \pi(a_u \mid s_u)\,p_{\mathrm{env}}(s_{u+1} \mid s_u, a_u).
\end{equation}
Since both $\mathbb{P}_{\pi_k}(\cdot \mid s_t)$ and $\mathbb{P}_{\pi_{k-1}}(\cdot \mid s_t)$ sum to $1$, subtracting $\tfrac{1}{2}$ from $R(s_T) \in [0, 1]$ leaves the difference of expectations unchanged while ensuring $\bigl|R(s_T) - \tfrac{1}{2}\bigr| \le \tfrac{1}{2}$:
\begin{align}
    \bigl|V^{\pi_k}(s_t) - V^{\pi_{k-1}}(s_t)\bigr|
    &= \left|\sum_{\tau_{\ge t}} \bigl(\mathbb{P}_{\pi_k}(\tau_{\ge t} \mid s_t) - \mathbb{P}_{\pi_{k-1}}(\tau_{\ge t} \mid s_t)\bigr)\,R(s_T)\right| \nonumber\\
    &= \left|\sum_{\tau_{\ge t}} \bigl(\mathbb{P}_{\pi_k}(\tau_{\ge t} \mid s_t) - \mathbb{P}_{\pi_{k-1}}(\tau_{\ge t} \mid s_t)\bigr)\left(R(s_T) - \frac{1}{2}\right)\right| \nonumber\\
    &\le \frac{1}{2}\sum_{\tau_{\ge t}} \bigl|\mathbb{P}_{\pi_k}(\tau_{\ge t} \mid s_t) - \mathbb{P}_{\pi_{k-1}}(\tau_{\ge t} \mid s_t)\bigr| \nonumber\\
    &= D_{\mathrm{TV}}\bigl(\mathbb{P}_{\pi_k}(\cdot \mid s_t),\, \mathbb{P}_{\pi_{k-1}}(\cdot \mid s_t)\bigr).
\end{align}
Squaring both sides and applying Pinsker's inequality $D_{\mathrm{TV}}(P, Q)^2 \le \tfrac{1}{2}D_{\mathrm{KL}}(P \,\|\, Q)$ gives
\begin{equation}
    \bigl(V^{\pi_k}(s_t) - V^{\pi_{k-1}}(s_t)\bigr)^2 \le \frac{1}{2}\,D_{\mathrm{KL}}\bigl(\mathbb{P}_{\pi_k}(\cdot \mid s_t) \,\|\, \mathbb{P}_{\pi_{k-1}}(\cdot \mid s_t)\bigr).
\end{equation}
Expanding the trajectory KL divergence, the environment transition probabilities $p_{\mathrm{env}}(s_{u+1} \mid s_u, a_u)$ cancel between numerator and denominator at every step:
\begin{align}
    D_{\mathrm{KL}}\bigl(\mathbb{P}_{\pi_k}(\cdot \mid s_t) \,\|\, \mathbb{P}_{\pi_{k-1}}(\cdot \mid s_t)\bigr)
    &= \mathbb{E}_{\tau_{\ge t} \sim \pi_k \mid s_t}\left[\log \frac{\mathbb{P}_{\pi_k}(\tau_{\ge t} \mid s_t)}{\mathbb{P}_{\pi_{k-1}}(\tau_{\ge t} \mid s_t)}\right] \nonumber\\
    &= \mathbb{E}_{\tau_{\ge t} \sim \pi_k \mid s_t}\left[\sum_{u=t}^{T-1} \log \frac{\pi_k(a_u \mid s_u)}{\pi_{k-1}(a_u \mid s_u)}\right] \nonumber\\
    &= \mathbb{E}_{\tau_{\ge t} \sim \pi_k \mid s_t}\left[\sum_{u=t}^{T-1} D_{\mathrm{KL}}\bigl(\pi_k(\cdot \mid s_u) \,\|\, \pi_{k-1}(\cdot \mid s_u)\bigr)\right],
\end{align}
where the last equality takes the conditional expectation over $a_u \sim \pi_k(\cdot \mid s_u)$ given $s_u$ at each step.
Substituting this identity into the Pinsker bound above yields
\begin{equation}
    \bigl(V^{\pi_k}(s_t) - V^{\pi_{k-1}}(s_t)\bigr)^2
    \le \frac{1}{2}\,\mathbb{E}_{\tau_{\ge t} \sim \pi_k \mid s_t}\left[\sum_{u=t}^{T-1} D_{\mathrm{KL}}\bigl(\pi_k(\cdot \mid s_u) \,\|\, \pi_{k-1}(\cdot \mid s_u)\bigr)\right].
\end{equation}
Thus, whenever PPO constrains the per-step policy divergence between $\pi_{k-1}$ and $\pi_k$ to be small, the resulting value drift $V^{\pi_k}(s_t) - V^{\pi_{k-1}}(s_t)$ remains small as well.

\subsection{Closed-Form Value-Space Target Smoothing}
\label{app:proof:target_smooth}

We next show that minimizing the proximal value objective in Section~\ref{sec:method:oa} simplifies in closed form to minimizing standard binary cross-entropy on the smoothed target $\tilde{y}_t$ in Equation~\eqref{eq:prox_obj}.

By Equation~\eqref{eq:bce}, the binary cross-entropy loss on the raw return $R(s_T)$ is
\begin{equation}
    \ell_{\mathrm{BCE}}\bigl(v_\phi(s_t), R(s_T)\bigr)
    = -R(s_T)\log v_\phi(s_t) - \bigl(1 - R(s_T)\bigr)\log\bigl(1 - v_\phi(s_t)\bigr),
\end{equation}
and expanding the Bernoulli KL divergence from $v_{k-1}(s_t)$ to $v_\phi(s_t)$ gives
\begin{align}
    &D_{\mathrm{KL}}\bigl(\mathrm{Ber}(v_{k-1}(s_t)) \,\|\, \mathrm{Ber}(v_\phi(s_t))\bigr) \nonumber\\
    &\qquad = v_{k-1}(s_t)\log\frac{v_{k-1}(s_t)}{v_\phi(s_t)} + \bigl(1 - v_{k-1}(s_t)\bigr)\log\frac{1 - v_{k-1}(s_t)}{1 - v_\phi(s_t)} \nonumber\\
    &\qquad = -v_{k-1}(s_t)\log v_\phi(s_t) - \bigl(1 - v_{k-1}(s_t)\bigr)\log\bigl(1 - v_\phi(s_t)\bigr) - H\bigl(v_{k-1}(s_t)\bigr),
\end{align}
where $H(p) = -p\log p - (1 - p)\log(1 - p)$ is the binary entropy, so $H\bigl(v_{k-1}(s_t)\bigr)$ does not depend on $\phi$.
Combining both expressions in the proximal objective of Section~\ref{sec:method:oa} and grouping the $\log v_\phi(s_t)$ and $\log\bigl(1 - v_\phi(s_t)\bigr)$ terms yields
\begin{align}
    &\ell_{\mathrm{BCE}}\bigl(v_\phi(s_t), R(s_T)\bigr) + \beta\,D_{\mathrm{KL}}\bigl(\mathrm{Ber}(v_{k-1}(s_t)) \,\|\, \mathrm{Ber}(v_\phi(s_t))\bigr) \nonumber\\
    &\qquad = -\bigl(\beta\,v_{k-1}(s_t) + R(s_T)\bigr)\log v_\phi(s_t) \nonumber\\
    &\qquad\quad - \Bigl(\beta\bigl(1 - v_{k-1}(s_t)\bigr) + \bigl(1 - R(s_T)\bigr)\Bigr)\log\bigl(1 - v_\phi(s_t)\bigr) - \beta\,H\bigl(v_{k-1}(s_t)\bigr).
\end{align}
Factoring out $1 + \beta > 0$ and substituting the smoothed target from Equation~\eqref{eq:prox_obj},
\begin{equation}
    \tilde{y}_t = \frac{\beta\,v_{k-1}(s_t) + R(s_T)}{1 + \beta}, \qquad
    1 - \tilde{y}_t = \frac{\beta\bigl(1 - v_{k-1}(s_t)\bigr) + \bigl(1 - R(s_T)\bigr)}{1 + \beta},
\end{equation}
we obtain
\begin{align}
    &\ell_{\mathrm{BCE}}\bigl(v_\phi(s_t), R(s_T)\bigr) + \beta\,D_{\mathrm{KL}}\bigl(\mathrm{Ber}(v_{k-1}(s_t)) \,\|\, \mathrm{Ber}(v_\phi(s_t))\bigr) \nonumber\\
    &\qquad = -(1 + \beta)\Bigl[\tilde{y}_t\log v_\phi(s_t) + (1 - \tilde{y}_t)\log\bigl(1 - v_\phi(s_t)\bigr)\Bigr] - \beta\,H\bigl(v_{k-1}(s_t)\bigr) \nonumber\\
    &\qquad = (1 + \beta)\,\ell_{\mathrm{BCE}}\bigl(v_\phi(s_t), \tilde{y}_t\bigr) - \beta\,H\bigl(v_{k-1}(s_t)\bigr).
\end{align}
Since $1 + \beta > 0$ is a constant factor and $\beta\,H\bigl(v_{k-1}(s_t)\bigr)$ does not depend on $\phi$, minimizing this proximal objective with respect to $\phi$ is equivalent to minimizing $\ell_{\mathrm{BCE}}\bigl(v_\phi(s_t), \tilde{y}_t\bigr)$.

\subsection{Variance Suppression and Error Contraction}
\label{app:proof:contraction}

We now derive the two properties of the smoothed target $\tilde{y}_t$ stated in Section~\ref{sec:method:oa}: quadratic suppression of conditional target variance and contraction of prior estimation error.

At iteration $k$, $v_{k-1}(s_t)$ is deterministic given $s_t$, while $R(s_T)$ has conditional mean $V^{\pi_k}(s_t)$ and conditional variance $\sigma_k^2(s_t) := \mathrm{Var}_{\pi_k}\bigl(R(s_T) \mid s_t\bigr)$.
Consequently, the conditional variance of $\tilde{y}_t$ is
\begin{align}
    \mathrm{Var}_{\pi_k}(\tilde{y}_t \mid s_t)
    &= \mathrm{Var}_{\pi_k}\left(\frac{\beta\,v_{k-1}(s_t) + R(s_T)}{1 + \beta} \,\middle|\, s_t\right) \nonumber\\
    &= \frac{\mathrm{Var}_{\pi_k}\bigl(R(s_T) \mid s_t\bigr)}{(1 + \beta)^2}
    = \frac{\sigma_k^2(s_t)}{(1 + \beta)^2}.
\end{align}
Next, consider the conditional population minimizer $\arg\min_{q \in (0, 1)} \mathbb{E}_{\pi_k}\bigl[\ell_{\mathrm{BCE}}(q, \tilde{y}_t) \mid s_t\bigr]$.
Since $\ell_{\mathrm{BCE}}(q, \tilde{y}_t)$ is linear in $\tilde{y}_t$, taking the conditional expectation over $\tilde{y}_t$ gives
\begin{align}
    \mathbb{E}_{\pi_k}\bigl[\ell_{\mathrm{BCE}}(q, \tilde{y}_t) \mid s_t\bigr]
    &= -\mathbb{E}_{\pi_k}[\tilde{y}_t \mid s_t]\log q - \bigl(1 - \mathbb{E}_{\pi_k}[\tilde{y}_t \mid s_t]\bigr)\log(1 - q) \nonumber\\
    &= D_{\mathrm{KL}}\Bigl(\mathrm{Ber}\bigl(\mathbb{E}_{\pi_k}[\tilde{y}_t \mid s_t]\bigr) \,\Big\|\, \mathrm{Ber}(q)\Bigr) + H\bigl(\mathbb{E}_{\pi_k}[\tilde{y}_t \mid s_t]\bigr),
\end{align}
which is uniquely minimized when $q$ equals the conditional mean of $\tilde{y}_t$:
\begin{equation}
    \mathbb{E}_{\pi_k}[\tilde{y}_t \mid s_t] = \frac{\beta\,v_{k-1}(s_t) + V^{\pi_k}(s_t)}{1 + \beta}.
\end{equation}
Subtracting $V^{\pi_k}(s_t)$ from $\mathbb{E}_{\pi_k}[\tilde{y}_t \mid s_t]$ and adding and subtracting $V^{\pi_{k-1}}(s_t)$ yields
\begin{align}
    \mathbb{E}_{\pi_k}[\tilde{y}_t \mid s_t] - V^{\pi_k}(s_t)
    &= \frac{\beta\bigl(v_{k-1}(s_t) - V^{\pi_k}(s_t)\bigr)}{1 + \beta} \nonumber\\
    &= \frac{\beta}{1 + \beta}\bigl(v_{k-1}(s_t) - V^{\pi_{k-1}}(s_t)\bigr) - \frac{\beta}{1 + \beta}\bigl(V^{\pi_k}(s_t) - V^{\pi_{k-1}}(s_t)\bigr).
\end{align}
Hence any prior estimation error $v_{k-1}(s_t) - V^{\pi_{k-1}}(s_t)$ contracts by the factor $\beta/(1 + \beta) < 1$ at each update instead of compounding across iterations.

\subsection{Optimal Proximal Weight}
\label{app:proof:smooth}

Finally, we derive the proximal weight $\beta$ that minimizes the conditional mean squared error between $\tilde{y}_t$ and the true value $V^{\pi_k}(s_t)$, yielding the inverse signal-to-noise ratio interpretation in Section~\ref{sec:method:oa}.

Decomposing $\tilde{y}_t - V^{\pi_k}(s_t)$ around its conditional mean $\mathbb{E}_{\pi_k}[\tilde{y}_t \mid s_t]$ yields
\begin{align}
    \mathbb{E}_{\pi_k}\Bigl[\bigl(\tilde{y}_t - V^{\pi_k}(s_t)\bigr)^2 \,\Big|\, s_t\Bigr]
    &= \bigl(\mathbb{E}_{\pi_k}[\tilde{y}_t \mid s_t] - V^{\pi_k}(s_t)\bigr)^2 + \mathrm{Var}_{\pi_k}(\tilde{y}_t \mid s_t) \nonumber\\
    &= \frac{\beta^2\bigl(v_{k-1}(s_t) - V^{\pi_k}(s_t)\bigr)^2 + \sigma_k^2(s_t)}{(1 + \beta)^2}.
\end{align}
For $v_{k-1}(s_t) \neq V^{\pi_k}(s_t)$, differentiating with respect to $\beta \ge 0$ via the quotient rule gives
\begin{align}
    &\frac{\partial}{\partial \beta}\,\mathbb{E}_{\pi_k}\Bigl[\bigl(\tilde{y}_t - V^{\pi_k}(s_t)\bigr)^2 \,\Big|\, s_t\Bigr] \nonumber\\
    &\qquad = \frac{2\beta\bigl(v_{k-1}(s_t) - V^{\pi_k}(s_t)\bigr)^2(1 + \beta) - 2\Bigl[\beta^2\bigl(v_{k-1}(s_t) - V^{\pi_k}(s_t)\bigr)^2 + \sigma_k^2(s_t)\Bigr]}{(1 + \beta)^3} \nonumber\\
    &\qquad = \frac{2\Bigl[\beta\bigl(v_{k-1}(s_t) - V^{\pi_k}(s_t)\bigr)^2 - \sigma_k^2(s_t)\Bigr]}{(1 + \beta)^3}.
\end{align}
This derivative is strictly negative for $\beta < \sigma_k^2(s_t)/\bigl(v_{k-1}(s_t) - V^{\pi_k}(s_t)\bigr)^2$ and strictly positive for $\beta > \sigma_k^2(s_t)/\bigl(v_{k-1}(s_t) - V^{\pi_k}(s_t)\bigr)^2$, so the conditional target error has the unique global minimizer
\begin{equation}
    \beta^\star(s_t) = \frac{\sigma_k^2(s_t)}{\bigl(v_{k-1}(s_t) - V^{\pi_k}(s_t)\bigr)^2}.
\end{equation}
When $v_{k-1}(s_t) \approx V^{\pi_{k-1}}(s_t)$, the denominator reduces to the squared value drift $\bigl(V^{\pi_k}(s_t) - V^{\pi_{k-1}}(s_t)\bigr)^2$, giving
\begin{equation}
    \beta^\star(s_t) \approx \frac{\sigma_k^2(s_t)}{\bigl(V^{\pi_k}(s_t) - V^{\pi_{k-1}}(s_t)\bigr)^2}.
\end{equation}
This ratio represents the policy update's inverse signal-to-noise ratio, dividing conditional return variance by squared value drift, and exceeds $1$ whenever return noise dominates single-step value drift as observed in Section~\ref{sec:exp:analysis}.

\subsection{Past--Future Decomposition of Advantage Estimators}
\label{app:decomp}

To clarify how a learned value model shapes credit assignment beyond group baselines, consider token step $t \in \{0, \dots, T-1\}$ with terminal return $R := R(s_T)$ and ground-truth credit given by the true advantage $A^\pi(s_t, a_t) = Q^\pi(s_t, a_t) - V^\pi(s_t)$.
Omitting GRPO's prompt-level standard-deviation scaling, which rescales all tokens of a prompt by a shared factor without altering relative credit within a trajectory, GRPO assigns each token $R - \hat{V}_0$ for a leave-one-out prompt baseline $\hat{V}_0$, which decomposes identically as
\begin{equation}
    \label{eq:decomp:grpo}
    R - \hat{V}_0
    =
    \underbrace{A^\pi(s_t, a_t)}_{\text{local credit}}
    +
    \underbrace{R - Q^\pi(s_t, a_t)}_{\text{future noise}}
    +
    \underbrace{V^\pi(s_t) - \hat{V}_0}_{\text{past offset}}.
\end{equation}
Here, the future noise $R - Q^\pi(s_t, a_t)$ captures the randomness of subsequent actions and tool observations after $(s_t, a_t)$, while the past offset $V^\pi(s_t) - \hat{V}_0$ captures how decisions prior to step $t$ shifted $V^\pi(s_t)$ away from the prompt baseline $\hat{V}_0$.
Under the policy gradient at state $s_t$, both extra terms vanish in expectation: since $Q^\pi(s_t, a_t) = \mathbb{E}_\pi[R \mid s_t, a_t]$ is the conditional mean of $R$, and since $V^\pi(s_t) - \hat{V}_0$ does not depend on the current action $a_t$, we have
\begin{equation}
    \label{eq:decomp:zero_mean}
    \mathbb{E}_\pi\bigl[R - Q^\pi(s_t, a_t) \mid s_t, a_t\bigr] = 0,
    \qquad
    \mathbb{E}_{a_t \sim \pi_\theta(\cdot \mid s_t)}\Bigl[\nabla_\theta \log \pi_\theta(a_t \mid s_t)\,\bigl(V^\pi(s_t) - \hat{V}_0\bigr)\Bigr] = 0,
\end{equation}
leaving $\mathbb{E}\bigl[\nabla_\theta \log \pi_\theta(a_t \mid s_t)\,(R - \hat{V}_0) \mid s_t\bigr] = \mathbb{E}\bigl[\nabla_\theta \log \pi_\theta(a_t \mid s_t)\,A^\pi(s_t, a_t) \mid s_t\bigr]$.
Thus GRPO optimizes the exact RL objective without bias, explaining why it performs strongly when scaled up with large compute.
Without asymptotic samples, however, both the future noise and the past offset remain substantial on individual trajectories, obscuring $A^\pi(s_t, a_t)$ over long horizons and limiting sample efficiency.

Now suppose we have a learned value model $v_\phi$, which need not be exact, and apply it through GAE in Equation~\eqref{eq:gae}.
With zero intermediate rewards prior to termination, writing $\hat{A}_t^\lambda = G_t^\lambda - v_\phi(s_t)$ defines the $\lambda$-return for $t < T - 1$ as
\begin{equation}
    \label{eq:lambda_return}
    G_t^\lambda
    :=
    v_\phi(s_t) + \hat{A}_t^\lambda
    =
    (1 - \lambda)\sum_{l=1}^{T-1-t}\lambda^{l-1}v_\phi(s_{t+l}) + \lambda^{T-1-t}R,
\end{equation}
with $G_{T-1}^\lambda = R$.
Varying $\lambda$ between the Monte Carlo return $G_t^1 = R$ at $\lambda = 1$ and one-step temporal-difference bootstrapping $G_t^0 = v_\phi(s_{t+1})$ at $\lambda = 0$ yields three regimes:
\begin{alignat}{4}
    &\text{$\lambda = 1$ (baseline):}\;\;
    & R - v_\phi(s_t)
    &= \underbrace{A^\pi(s_t, a_t)}_{\text{local credit}}
    &&{}+{} \underbrace{R - Q^\pi(s_t, a_t)}_{\text{future noise}}
    &&{}+{} \underbrace{V^\pi(s_t) - v_\phi(s_t)}_{\text{past estimation error}}, \label{eq:decomp:lam1} \\[3pt]
    &\text{$\lambda = 0$ (full bootstrapping):}\;\;
    & G_t^0 - v_\phi(s_t)
    &= \underbrace{A^\pi(s_t, a_t)}_{\text{local credit}}
    &&{}+{} \underbrace{G_t^0 - Q^\pi(s_t, a_t)}_{\text{future estimation error}}
    &&{}+{} \underbrace{V^\pi(s_t) - v_\phi(s_t)}_{\text{past estimation error}}, \label{eq:decomp:lam0} \\[3pt]
    &\text{$\lambda \in (0, 1)$ (GAE):}\;\;
    & G_t^\lambda - v_\phi(s_t)
    &= \underbrace{A^\pi(s_t, a_t)}_{\text{local credit}}
    &&{}+{} \underbrace{G_t^\lambda - Q^\pi(s_t, a_t)}_{\text{damped noise + error}}
    &&{}+{} \underbrace{V^\pi(s_t) - v_\phi(s_t)}_{\text{past estimation error}}. \label{eq:decomp:gae}
\end{alignat}
\begin{itemize}
    \item \textbf{Baseline ($\lambda = 1$).}
    Using $v_\phi(s_t)$ purely as a state baseline reduces the past offset to $V^\pi(s_t) - v_\phi(s_t)$ without touching the expected RL objective since $v_\phi(s_t)$ does not depend on $a_t$, keeping policy updates safe even when $v_\phi$ is inaccurate while leaving the full future noise $R - Q^\pi(s_t, a_t)$ undamped.
    \item \textbf{Full bootstrapping ($\lambda = 0$).}
    Replacing $R$ with $v_\phi(s_{t+1})$ eliminates downstream sampling noise beyond $s_{t+1}$, reducing the future term to $v_\phi(s_{t+1}) - Q^\pi(s_t, a_t)$.
    However, since $s_{t+1}$ depends on $a_t$, any inaccuracy in $v_\phi(s_{t+1})$ directly biases the expected RL objective, making full bootstrapping impractical whenever $v_\phi$ is imperfect.
    \item \textbf{GAE ($\lambda \in (0, 1)$).}
    Non-degenerate GAE interpolates between the two extremes, damping future noise while introducing value-model bias into the expected RL objective according to $\lambda$.
\end{itemize}

With suboptimal value models, prior LLM RL recipes pin $\lambda$ at or very near $1$ so that value errors barely touch the RL objective and cannot destabilize policy learning~\citep{yuan2025s,yue2025vapo,hou2026sao}.
Maintaining an accurate value model online allows PAC to lower $\lambda$ to $0.9$, where the weight $\lambda^{T-1-t}$ on the terminal reward $R$ in Equation~\eqref{eq:lambda_return} halves roughly every $7$ tokens since $0.9^7 \approx 0.48$, while the remaining weight $1 - \lambda^{T-1-t}$ comes from bootstrapped value predictions.
Over trajectories of thousands of tokens, this direct signal from $R$ vanishes everywhere except the final few tokens, so the actor learns almost entirely from value predictions.

Although classical RL views any bias to the expected RL objective as undesirable, we argue that under reward misspecification, biasing credit assignment through a pretraining-aligned value model can instead be beneficial.
We discuss this effect in detail in Section~\ref{sec:exp:ood}.

\end{document}